\documentclass[10pt,twocolumn,a4paper]{article}
\usepackage[margin=0.52in,top=0.50in,bottom=0.50in,columnsep=0.22in]{geometry}
\usepackage{iftex}
\usepackage{textcomp}
\usepackage{amsmath,mathtools}
\ifPDFTeX
  \usepackage[T1]{fontenc}
  \usepackage[utf8]{inputenc}
  \IfFileExists{newtxtext.sty}{\usepackage{newtxtext}\usepackage{newtxmath}}{\usepackage{mathptmx}}
\else
  \usepackage{mathptmx}
  \usepackage[no-math]{fontspec}
  \IfFontExistsTF{Times New Roman}{\setmainfont{Times New Roman}}{\setmainfont{Liberation Serif}}
\fi
\usepackage{microtype}
\usepackage{graphicx,booktabs,tabularx,array,threeparttable}
\usepackage[numbers,sort&compress]{natbib}
\usepackage{xcolor,url}
\usepackage[colorlinks=true,linkcolor=blue,citecolor=blue,urlcolor=blue]{hyperref}
\usepackage[nameinlink,noabbrev]{cleveref}
\usepackage{caption}
\usepackage{titlesec}
\usepackage{dblfloatfix}
\usepackage{orcidlink}

\graphicspath{{figures/}}
\newcommand{\pp}{\ensuremath{\,\mathrm{pp}}}
\newcommand{\sg}{\operatorname{sg}}
\newcommand{\ind}{\mathbf{1}}
\newcommand{\m}{\textminus}  

\titlespacing*{\section}{0pt}{7pt}{4pt}
\titlespacing*{\subsection}{0pt}{5pt}{3pt}
\AtBeginDocument{%
  \setlength{\abovedisplayskip}{5pt}\setlength{\belowdisplayskip}{5pt}%
  \setlength{\abovedisplayshortskip}{3pt}\setlength{\belowdisplayshortskip}{3pt}}

\crefname{figure}{Fig.}{Figs.}
\Crefname{figure}{Fig.}{Figs.}
\crefname{table}{Table}{Tables}
\Crefname{table}{Table}{Tables}
\crefname{equation}{Eq.}{Eqs.}
\Crefname{equation}{Eq.}{Eqs.}
\creflabelformat{equation}{#2(#1)#3}

\title{\vspace{-1.5em}\bfseries Same-Meaning Marker Redraws and Image Transformations in Mammography Classifiers: An Exploratory Paired Audit on CBIS-DDSM}
\author{Md Mehedi Hasan \orcidlink{0009-0000-1078-5778}$^{1,*}$ \quad Nayeem Hasan$^{1}$ \quad Khondker Fariha Hossain$^{1}$\\[8pt]
\small $^{1}$School of Informatics, Computing, and Cyber Systems, Northern Arizona University, Flagstaff, Arizona, USA}
\date{} 
\begin{document}
\maketitle
\vspace{-1.8em}

\begin{abstract}
Mammography classifiers receive the whole image, including burned-in laterality and view markers, yet a score change after editing a marker cannot be attributed without a control for the edit itself. We report two exploratory audits on CBIS-DDSM. In a held-out marker audit, a frozen scratch-trained ResNet-18 (Scratch) scored original images, same-meaning marker redraws, and background (off-tissue) sham edits matched in aggregate pixel change. Only 78 of 349 test participants were eligible (56 non-malignant, 22 malignant), below the planned 171. The implementation-defined signed redraw-minus-sham mean was $+0.73$ percentage points (pp) of predicted malignancy probability (95\% bootstrap CI $-0.32$ to $+1.90$). In a post hoc analysis, the redraw moved scores from the original by 2.626\pp\ more than the sham did (95\% CI 1.816 to 3.582). In a separate, reused validation cohort ($N=244$), Scratch and a SimSiam-pretrained, fine-tuned ResNet-18 (SimSiam-FT) scored original, CLAHE, padded-canvas $0^\circ$, and $\pm5^\circ$ images. Padding and resizing alone moved scores by 14.24\pp\ (Scratch) and 17.54\pp\ (SimSiam-FT). Against original images, Scratch AUROC changed by $-0.093$ at $-5^\circ$ (95\% CI $-0.156$ to $-0.028$) and $-0.089$ at $+5^\circ$ ($-0.147$ to $-0.029$); against padded $0^\circ$, every rotation interval included zero. Between-checkpoint AUROC intervals for CLAHE and both rotations included zero. The results describe these edits, checkpoints, and references; they do not establish a marker-specific effect, robustness, or clinical utility.
\end{abstract}
\vspace{0.3em}\vspace{0.5em}

\section{Introduction}
\begin{figure*}[!t]
\centering
\includegraphics[width=\textwidth]{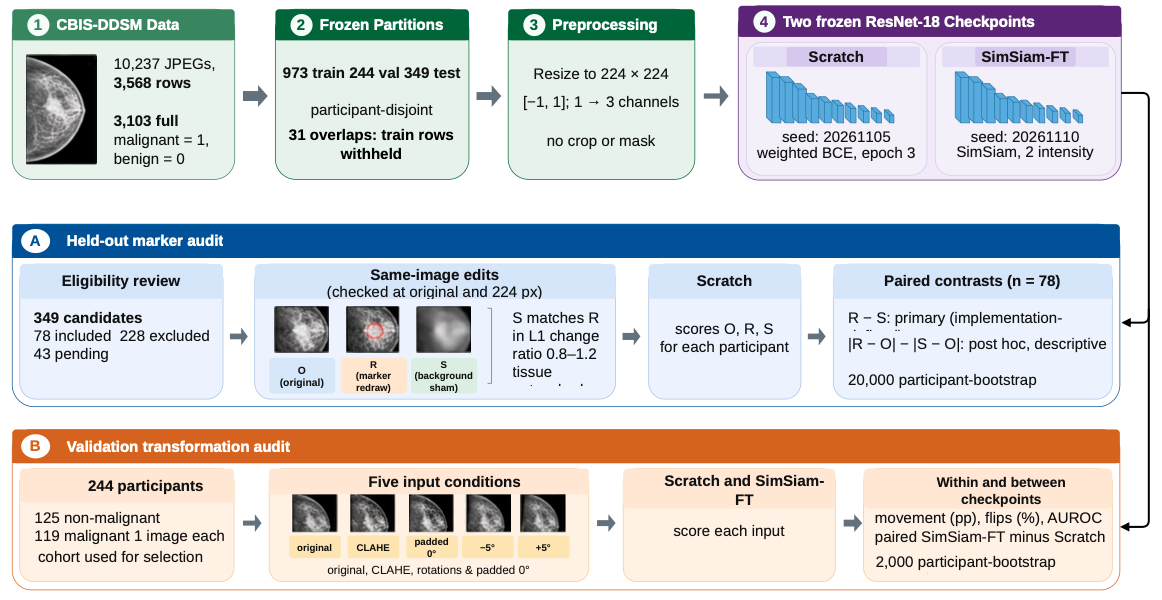}
\caption{Study pipeline. Steps 1 to 4 (data, frozen participant-disjoint partitions, preprocessing, and the two frozen checkpoints) are shared. Branch A scores original, marker-redraw, and background-sham versions of each eligible held-out image with Scratch; Branch B scores five input conditions of the reused validation cohort with Scratch and SimSiam-FT. The branches' participants are disjoint and their results are never pooled; $\tau$ is each checkpoint's frozen decision threshold.}
\label{fig:pipeline}
\end{figure*}
Radiograph classifiers can learn image features that predict labels in a development dataset without representing the pathology of interest. Networks have identified hospital or department from chest radiographs, with weaker performance under external evaluation \citep{zech2018confounding}. COVID-19 classifiers have also relied on acquisition-related cues, including laterality tokens and image borders \citep{degrave2021covid}. These findings illustrate shortcut learning: a model may use a reliable but unintended association rather than the intended clinical signal \citep{geirhos2020shortcut}. In mammography, view-marker-only inputs have been reported to carry predictive information, while radio-opaque artifacts have been associated with changes in model outputs and performance \citep{tsue2023shortcuts,schueppert2025artefacts}. Such reliance can be hard to see: pooling multi-institutional data can mask shortcut-like behavior in medical imaging foundation models \citep{germani2026shortcut}, and the invariances learned by contrastive self-supervision can suppress subtle but clinically important features \citep{wei2026spurious}.

As AI enters screening practice, through prospective workflow evaluations \citep{devries2026gemini} and score-based early alerts \citep{hickman2026scores}, sensitivity to non-anatomical image content becomes a practical concern. A focused question concerns the same image: does replacing a burned-in marker with a rendering that preserves its meaning change a fixed classifier's malignancy score more than an equally large edit elsewhere? A marker edit alone cannot answer this, because any pixel modification may alter a prediction. We therefore compared the original image, a same-meaning redraw, and a background (off-tissue) sham edit matched in aggregate pixel change.

We also examined sensitivity to contrast-limited adaptive histogram equalization (CLAHE) and small rotations. Rotating without cropping requires an expanded canvas, and even padded $0^\circ$ changes geometry and resizing, so we report rotation effects against both padded $0^\circ$ and the original. This extension compared the frozen scratch-trained ResNet-18 of the marker audit (Scratch) with a standard-SimSiam-pretrained, fine-tuned ResNet-18 (SimSiam-FT) \citep{chen2021simsiam}; SimSiam pretraining used no marker edits.

We asked: (1) among eligible held-out participants, what is the signed redraw-minus-sham score difference? (2) How do CLAHE and $\pm5^\circ$ rotations change scores, thresholded decisions, and AUROC for two fixed checkpoints? (3) Do participant-aligned checkpoint contrasts support a claim of preserved discrimination? The contribution is an audit design, a sham-controlled same-image edit comparison and a reference-aware transformation analysis, not a new model or a causal test of marker meaning.

\section{Related Work}
CBIS-DDSM is a curated subset of the Digital Database for Screening Mammography, distributed through The Cancer Imaging Archive with digitized film mammograms, pathology labels, and lesion annotations \citep{sawyerlee2016cbis,lee2017curated}. Multiple case-description rows and images per participant require careful mapping and participant-level partitioning. Tsue et al.\ trained a marker-only classifier and reported AUROC 0.691 \citep{tsue2023shortcuts}; Schueppert et al.\ examined radio-opaque artifact detection and its associations with downstream performance and thresholds \citep{schueppert2025artefacts}. Acquisition also matters: a comparison of four short-term risk algorithms across two UK screening sites with different mammography systems called for fine-tuning to generalize to unseen systems \citep{rothwell2026risk}, a longitudinal risk model showed cross-cohort domain shift \citep{zhou2026starisk}, and simulated breast-in-breast and motion artefacts lowered mass signal-difference-to-noise ratio in contrast-enhanced mammography by up to 76\% and 60\% \citep{houbrechts2026artefacts}. Our narrower question is within-image score sensitivity to a same-meaning redraw versus an off-tissue edit matched in aggregate pixel magnitude. This differs from establishing marker predictiveness or artifact-associated performance differences, and it does not identify a semantic causal effect. Clinical-scale mammography evaluations use different cohorts and reference standards, so their performance estimates are not directly comparable \citep{mckinney2020screening}.

SimSiam learns representations by matching two augmented views through an encoder, projector, and predictor, with stop-gradient on the target branch and no negative pairs \citep{chen2021simsiam}. Anatomy-aware contrastive pretraining with cross-view fusion has reported ROC-AUC 0.942 on CBIS-DDSM \citep{lyu2026sclaf}; our intensity-only SimSiam arm is a deliberately minimal comparator, not a competitive model. CLAHE equalizes local histograms while clipping contrast amplification \citep{zuiderveld1994clahe}. Common-corruption benchmarks show that classifiers can respond to perturbations that leave semantic labels unchanged \citep{hendrycks2019corruptions}. Whether a transformation preserves diagnostic content after mammogram resizing remains an empirical question.

\section{Methodology}
This section describes the shared data preparation and the two frozen classifiers, then the two separate audits built on them (\cref{fig:pipeline}). Branch A tests whether a same-meaning marker redraw moves Scratch's scores more than a matched background sham on eligible held-out images. Branch B measures how CLAHE, padding, and small rotations change the scores, thresholded decisions, and AUROC of Scratch and SimSiam-FT on the reused validation cohort.
\subsection{Dataset and experimental setup}
The study had two separate branches (\cref{fig:pipeline}). Branch A used the official CBIS-DDSM test partition for the held-out marker audit with one frozen classifier. Branch B reused the 244-participant development-validation cohort to compare transformations across two fixed classifiers. Participants were not shared between branches, and results were never pooled. Both analyses are exploratory: Branch A did not meet its feasibility target, and Branch B reused data involved in checkpoint and threshold selection.

The local export contained 10,237 JPEG files and 10,237 metadata rows in \texttt{dicom\_info.csv}. Four mass and calcification train/test case-description files contained 3,568 rows. StudyInstanceUID--SeriesInstanceUID mapping yielded 3,103 distinct full-image paths; 465 rows repeated an image. Cropped lesion images and ROI masks were not classifier inputs. Labels were mapped as malignant $=1$ and benign or benign-without-callback $=0$. Seventeen image paths had conflicting row-level labels; the implemented rule assigned malignant if any associated selected row was malignant. This was programmatic aggregation, not case-level adjudication.

Thirty-one participants occurred in both official training and test lists; their training-side rows (64 images) were withheld from development. The remaining 1,217 development participants were split at participant level, stratified by label (seed 42; validation fraction 0.20). Frozen partitions contained 973 training participants (1,921 image rows), 244 validation participants (473 rows), and 349 test participants (645 rows). Validation analyses used one deterministic image per participant (125 non-malignant, 119 malignant). Training used image-level labels; development selection and held-out evaluation used the maximum label over a participant's eligible images, not necessarily the selected image's label.

Full grayscale JPEGs were resized directly to $224\times224$ with bilinear interpolation, scaled to $[0,1]$, and normalized to $[-1,1]$. The single channel was repeated three times for ResNet-18. Direct square resizing changes aspect ratio and can suppress small diagnostic structures; no breast crop, ROI crop, lesion mask, or tissue mask was applied to classifier inputs.

\subsection{Models and thresholds}
A development screen compared $32\times32$ pixel logistic regression, a compact four-convolution CNN, and a scratch ResNet-18 \citep{he2016resnet}. Neural models used five AdamW epochs (learning rate $10^{-4}$) and participant-weighted binary cross-entropy (BCE):
\begin{equation}
\begin{aligned}
\mathcal L_{\rm BCE}&=-\frac{1}{\sum_j w_j}\sum_j w_j\Big[y_j\log\sigma(z_j)\\
&\qquad +(1-y_j)\log(1-\sigma(z_j))\Big],\quad w_j=\frac{1}{n_{u(j)}},
\end{aligned}
\end{equation}
where $n_{u(j)}$ is the number of training images from participant $u(j)$, giving each participant equal total weight. Scratch (seed 20261105) was taken at epoch 3 of 5 and frozen; its threshold, 0.5806, maximized validation Youden's $J$ \citep{youden1950}.

For SimSiam-FT, a randomly initialized ResNet-18 encoder was pretrained with standard SimSiam on two intensity-only views: brightness perturbation $[-0.025,0.025]$, contrast factor $[0.95,1.05]$, and Gaussian noise (SD 0.006); flips, crops, and rotations were omitted. With $z_k$ the projected embedding of view $k$, $p_k$ its predictor output, and $\sg$ the stop-gradient operator, the objective was
\begin{equation}
\mathcal L_{\rm SimSiam}=-\tfrac12[\cos(p_1,\sg(z_2))+\cos(p_2,\sg(z_1))].
\label{eq:simsiam}
\end{equation}
Pretraining used SGD, batch size 8, 25 epochs, and 6,000 steps on training images only. The projector and predictor were discarded and the encoder was fine-tuned for five supervised epochs; epoch 3 was selected by validation BCE, with frozen threshold 0.4085. The archived records document the Scratch threshold rule; they do not preserve the epoch-selection criteria or the rule behind the SimSiam-FT threshold. A seed-20261110 scratch model served only as a development comparator. Scratch and SimSiam-FT differ in initialization, seed, training budget, and threshold, not only in pretraining.

\subsection{Held-out marker audit}
One image per test participant was selected by a deterministic SHA-256 rule before review. Eligibility required a complete, readable burned-in marker matching frozen side/view metadata; no clip or lesion annotation in the marker region; a reviewer-approved marker box outside a conservative tissue mask at native and model resolution; and a separate text-free sham box meeting the same placement and magnitude checks. Model scores were not used for eligibility. Marker localization and eligibility used a single AI-assisted visual review without independent human confirmation; the AI model version and review prompt are not documented in the available artifacts. Pathology context was visible before 12 final decisions, and expected side/view metadata before 24 saved transcriptions. The candidate-level review log was unavailable, so the number of those 12 decisions retained among the 78 included participants could not be verified.

The conservative tissue mask used Otsu thresholding, the largest connected component, and three dilation iterations; it guarded edit placement only and was never applied to classifier inputs. The redraw replaced the marker box with the median surrounding background and rendered the reviewed side/view text horizontally. The sham was a background (off-tissue) edit: a smooth, low-frequency luminance field applied to a separate text-free box outside the tissue mask, leaving the original marker unchanged. For original image $x$, redraw $x_R$, sham $x_S$, and protected tissue pixels $M$:
\begin{equation}
\begin{gathered}
0.8\leq\frac{\|x_S-x\|_1}{\|x_R-x\|_1}\leq1.2,\\
\max_{u\in M}|x_R(u)-x(u)|=\max_{u\in M}|x_S(u)-x(u)|=0.
\end{gathered}
\label{eq:editchecks}
\end{equation}
Checks were applied at native and $224\times224$ resolution. The ratio matches aggregate pixel change, not location, texture, frequency, or salience.

The precision-based feasibility target of 171 participants assumed a worst-case paired SD of 1, a 95\% normal approximation, and an interval half-width of 0.15; it was not a power calculation. The observed paired SD of the primary contrast was 5.03 percentage points (pp) of predicted probability, far below that worst case, so the shortfall limits representativeness more than precision. With $p_{iO}$, $p_{iR}$, and $p_{iS}$ the predicted malignancy probabilities for the original, redraw, and sham, the implementation-defined primary contrast was
\begin{equation}
\Delta_{RS}=\frac{1}{n}\sum_{i=1}^{n}(p_{iR}-p_{iS}),\quad n=78.
\label{eq:marker}
\end{equation}
The protocol did not specify signed versus absolute summarization; the implementation used the signed contrast, which can cancel opposing changes. After examining the held-out results, we added the post hoc excess absolute movement
\begin{equation}
\Delta_{\rm excess}=\frac{1}{n}\sum_{i=1}^{n}\bigl(|p_{iR}-p_{iO}|-|p_{iS}-p_{iO}|\bigr).
\label{eq:excess}
\end{equation}
Positive values indicate greater average movement from the original under the redraw than under the sham. This endpoint is descriptive, not confirmatory.

\subsection{Transformation extension and analysis}
For each of the 244 validation participants, both fixed checkpoints scored original, CLAHE (OpenCV clip limit 2.0; $8\times8$ tiles), padded $0^\circ$, and $\pm5^\circ$ images. The padded canvas contained the rotated bounding box plus four pixels in each dimension and was then resized to $224\times224$. Rotations used bilinear interpolation and black fill. CLAHE and padded $0^\circ$ were compared with the original; rotations were compared with padded $0^\circ$ and, separately, with the original. Padding is not an identity operation: margins, tissue occupancy, effective scale, and interpolation change. An archived input check confirmed that the original condition reproduced the standard preprocessing exactly (no differing pixels in any of the 244 inputs) and that rotation preserved aggregate resized intensity relative to padded $0^\circ$ (mean intensity-sum ratio 0.996 at both angles); it does not establish anatomical equivalence.

For checkpoint $m$ with frozen threshold $t_m$, participant $i$, condition $c$, and stated reference $r(c)$, absolute movement and decision flip were
\begin{equation}
\begin{aligned}
A_{imc}&=|p_{imc}-p_{im,r(c)}|,\\
F_{imc}&=\ind\bigl[\ind(p_{imc}\ge t_m)\ne\ind(p_{im,r(c)}\ge t_m)\bigr],
\end{aligned}
\label{eq:movement}
\end{equation}
where $\ind(\cdot)$ is 1 when its condition holds and 0 otherwise. The paired checkpoint contrast is
\begin{equation}
\bar D_c=\frac1N\sum_{i=1}^{N}(A_{i,\mathrm{SimSiam\text{-}FT},c}-A_{i,\mathrm{Scratch},c}),
\label{eq:paired}
\end{equation}
so negative values indicate less average movement for SimSiam-FT. Mean movement and movement differences are in pp of predicted probability; flip rates are percentages and their differences are in pp; AUROC values and differences are on the AUROC scale \citep{fawcett2006roc}. Because the checkpoints use different thresholds, flip-rate contrasts compare different operating points. Accuracy, sensitivity, specificity, Brier score \citep{brier1950}, and log loss were also calculated.

Uncertainty used participant-bootstrap percentile intervals \citep{efron1993bootstrap}: 20,000 resamples for the marker contrasts and 2,000 for the extension, with participant-aligned resampling (seed 20261128) for checkpoint contrasts. Intervals condition on fixed models and do not capture training variability, review error, or selection. Marker-audit AUROC, Brier, and log-loss intervals were not saved. Marginal Wilson 95\% intervals for accuracy, sensitivity, and specificity were derived from saved confusion counts; they are not paired-difference intervals. No multiplicity adjustment or AUROC noninferiority margin was prespecified.

\textbf{Verification.} \Cref{tab:evidence} separates checks recorded by an archived audit, made while the Branch B predictions were available, from checks made for this revision. Participant-level predictions, images, and checkpoints were not available for this revision, so we checked reported values against the archived aggregate files and derived only quantities that aggregates determine.

\begin{table}[!t]
\centering\footnotesize
\caption{Evidence behind the reported values. Archived checks were recorded when participant-level predictions were available; revision checks used only the archived aggregate files.}\label{tab:evidence}
\setlength{\tabcolsep}{3pt}
\begin{tabularx}{\columnwidth}{@{}>{\raggedright\arraybackslash}X>{\raggedright\arraybackslash}p{0.33\columnwidth}@{}}\toprule
Item & Basis and status\\\midrule
Branch B participant IDs and labels aligned across checkpoints & Archived audit; verified\\
All ten Branch B condition-level point estimates recomputed from predictions; saved intervals match the run record & Archived audit; verified\\
Original condition reproduces standard preprocessing & Archived input check; verified\\
Result values in all tables and in \cref{fig:marker,fig:transforms} (except the seed-20261110 comparator row) & Aggregate files; checked in this revision\\
Wilson intervals, flip-count bounds, reference baselines, differences in AUROC change & Aggregate files; derived in this revision\\
Scratch threshold by validation Youden's $J$ & Aggregate record; confirmed\\
Epoch-selection criteria; SimSiam-FT threshold rule & Not preserved; unverified\\
Exact paired marker flips; marker AUROC, Brier, and log-loss intervals; intervals for differences in AUROC change & Need participant-level predictions; not computed\\
Retained count of the 12 pathology-visible decisions; exclusion reasons & Need candidate-level review log; unavailable\\
Review of the 43 pending cases; independent human review & Need source images and reviewers; not done\\
Illustrations of the edited inputs & Need verified study images; not produced\\
\bottomrule\end{tabularx}
\end{table}

\section{Results}
We report the cohorts first, then each branch on its own, because the two branches share no participants and are never pooled. Branch A results are paired contrasts against the original and the sham, on the score scale. Branch B results are given within each checkpoint against the original and padded $0^\circ$ references, and then as paired SimSiam-FT minus Scratch contrasts.
\subsection{Cohorts and development screen}
Eligibility was selective by pathology class (\cref{tab:eligibility}): 28.1\% (56/199) of non-malignant and 14.7\% (22/150) of malignant participants were included, so malignant prevalence fell from 43.0\% among candidates to 28.2\% among those included. The cohort was 93 participants short of the target and eight malignant participants short of the planned minimum of 30 per class; including every pending case would give at most 121. The held-out analysis is therefore exploratory. \Cref{tab:models} lists the development screen; these single-seed validation values informed model selection and are not independent test performance.

\begin{table}[!t]
\centering\footnotesize
\caption{Held-out screening by participant-level pathology class.}\label{tab:eligibility}
\begin{tabular}{@{}lrrr@{}}
\toprule Decision & Non-malignant & Malignant & Total\\\midrule
Included & 56 & 22 & 78\\
Excluded & 116 & 112 & 228\\
Pending & 27 & 16 & 43\\
Total & 199 & 150 & 349\\\bottomrule
\end{tabular}
\par\smallskip\raggedright\scriptsize
Screening checked marker legibility and side/view agreement, annotation or clip overlap, off-tissue placement, and sham feasibility. Exclusion reasons by class and pathology-visible inclusions were not recoverable from the archived aggregates.
\end{table}

\begin{table}[!t]
\centering\caption{Development screen on the validation cohort (244 participants).}\label{tab:models}\footnotesize
\setlength{\tabcolsep}{4pt}
\begin{tabular}{@{}llccc@{}}\toprule Model & Seed & Epoch & AUROC & Log loss\\\midrule
Pixel logistic & 20261105 & -- & 0.636 & 0.678\\
Compact CNN & 20261105 & n.r. & 0.554 & 0.690\\
Scratch (evaluated) & 20261105 & 3/5 & 0.647 & 0.663\\
Scratch comparator & 20261110 & 1/5 & 0.610 & 0.688\\
\textbf{SimSiam-FT (evaluated)} & \textbf{20261110} & \textbf{3/5} & \textbf{0.676} & \textbf{0.647}\\\bottomrule\end{tabular}
\par\smallskip\raggedright\scriptsize n.r.: not recorded. Bold: best AUROC and log loss. Thresholds: Scratch 0.5806 (validation Youden's $J$); SimSiam-FT 0.4085.\end{table}

\begin{table}[!t]
\centering\caption{Held-out marker audit for Scratch ($n=78$). Wilson CI: marginal Wilson 95\% interval at the frozen threshold; other intervals were not saved.}\label{tab:marker}\footnotesize
\setlength{\tabcolsep}{4pt}\begin{tabular}{@{}lccc@{}}\toprule Metric & Original & Redraw & Sham\\\midrule
AUROC & 0.589 & 0.605 & 0.585\\
Brier & 0.2564 & 0.2549 & 0.2569\\
Log loss & 0.709 & 0.704 & 0.710\\
Accuracy & 0.603 & 0.615 & 0.628\\
\quad Wilson CI & [0.492, 0.704] & [0.504, 0.716] & [0.517, 0.727]\\
Sensitivity & 0.364 & 0.409 & 0.364\\
\quad Wilson CI & [0.197, 0.570] & [0.233, 0.613] & [0.197, 0.570]\\
Specificity & 0.696 & 0.696 & 0.732\\
\quad Wilson CI & [0.567, 0.801] & [0.567, 0.801] & [0.604, 0.830]\\\bottomrule\end{tabular}\end{table}

\begin{figure}[!t]
\centering
\includegraphics[width=\columnwidth]{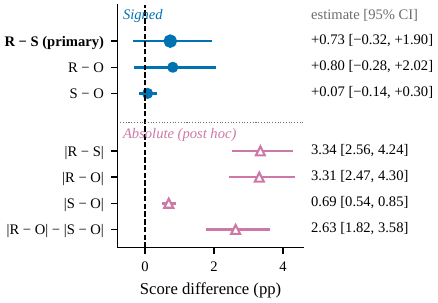}
\caption{Paired marker contrasts for Scratch on the 78 eligible held-out participants (O, original; R, marker redraw; S, background sham), in pp with 95\% participant-bootstrap percentile intervals (20,000 resamples). The signed $R-S$ contrast (bold) is the implementation-defined primary; absolute contrasts were added post hoc and are descriptive and unadjusted. Condition-level AUROC and Brier values are in \cref{tab:marker}.}
\label{fig:marker}
\end{figure}

\begin{table*}[!t]
\centering\footnotesize
\caption{Transformation results on the reused validation cohort ($N=244$). Movement and flips use the stated reference; brackets are 95\% participant-bootstrap intervals.}\label{tab:transforms}
\setlength{\tabcolsep}{5pt}\begin{tabular}{@{}llcccc@{}}\toprule
Checkpoint (threshold) & Condition (reference) & AUROC & Log loss & Movement (pp) & Flips (\%)\\\midrule
Scratch (0.5806) & Original & $0.647\;[0.578, 0.714]$ & 0.663 & -- & --\\
 & CLAHE (original) & $0.630\;[0.561, 0.699]$ & 0.670 & $4.82\;[4.32, 5.35]$ & $11.1\;[7.38, 15.16]$\\
 & \textbf{Padded $0^\circ$ (original)} & \textbf{0.530 [0.460, 0.602]} & \textbf{0.739} & \textbf{14.24 [12.87, 15.70]} & \textbf{31.6 [25.82, 37.70]}\\
 & Rotation $-5^\circ$ (padded $0^\circ$) & $0.553\;[0.481, 0.628]$ & 0.751 & $8.78\;[7.92, 9.74]$ & $24.6\;[19.26, 29.92]$\\
 & Rotation $+5^\circ$ (padded $0^\circ$) & $0.557\;[0.485, 0.631]$ & 0.750 & $8.90\;[8.02, 9.81]$ & $21.7\;[16.39, 27.05]$\\\midrule
SimSiam-FT (0.4085) & Original & $0.676\;[0.611, 0.740]$ & 0.647 & -- & --\\
 & CLAHE (original) & $0.672\;[0.607, 0.734]$ & 0.656 & $3.87\;[3.46, 4.33]$ & $9.4\;[5.74, 13.52]$\\
 & \textbf{Padded $0^\circ$ (original)} & \textbf{0.643 [0.575, 0.716]} & \textbf{0.697} & \textbf{17.54 [16.05, 19.19]} & \textbf{40.6 [34.02, 46.72]}\\
 & Rotation $-5^\circ$ (padded $0^\circ$) & $0.643\;[0.573, 0.716]$ & 0.693 & $2.28\;[2.07, 2.49]$ & $0.4\;[0, 1.23]$\\
 & Rotation $+5^\circ$ (padded $0^\circ$) & $0.627\;[0.556, 0.699]$ & 0.704 & $2.20\;[2.01, 2.41]$ & $0.8\;[0, 2.05]$\\
\bottomrule\end{tabular}
\par\smallskip\footnotesize Movement: mean absolute change in predicted probability. Flips: share of decisions that changed at the checkpoint's frozen threshold. Bold: the padded-canvas control, which produced the largest movement and flip rate for both checkpoints.
\end{table*}

\begin{figure*}[!t]
\centering
\includegraphics[width=0.78\textwidth]{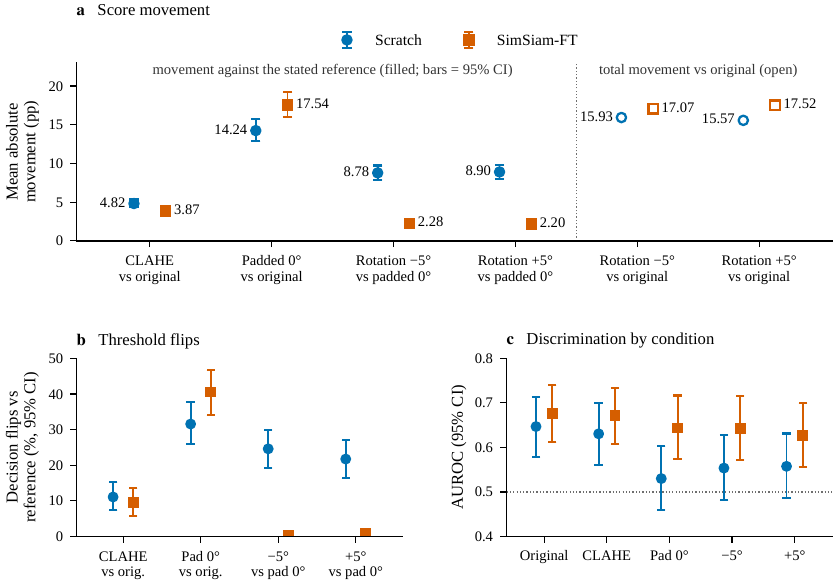}
\caption{CLAHE and rotation results for Scratch and SimSiam-FT on the reused validation cohort ($N=244$). (a) Mean absolute score movement: filled markers against the stated reference with 95\% participant-bootstrap intervals; open markers, total movement of rotated images from the original (point estimates). (b) Decision-flip rate against the stated reference at each checkpoint's frozen threshold, with 95\% intervals. (c) AUROC by condition with 95\% bootstrap intervals; dotted line, chance.}
\label{fig:transforms}
\end{figure*}

\begin{table*}[!t]
\centering\footnotesize
\caption{Within-checkpoint transformation effects ($N=244$): changes in AUROC against the original and against padded $0^\circ$, and total rotation movement and flips against the original. Estimates with 95\% participant-bootstrap intervals; $\dagger$, referenced to the original and reported in \cref{tab:transforms}. Bold rows: the AUROC change against the original has a 95\% interval that excludes zero.}\label{tab:within}
\setlength{\tabcolsep}{4pt}\begin{tabular}{@{}llcccc@{}}\toprule
Checkpoint & Condition & \shortstack{Movement vs original\\(pp)} & \shortstack{Flips vs original\\(\%)} & \shortstack{$\Delta$AUROC\\vs original} & \shortstack{$\Delta$AUROC\\vs padded $0^\circ$}\\\midrule
Scratch & CLAHE & $\dagger$ & $\dagger$ & $ -0.016\;[-0.042, +0.009] $ & --\\
\textbf{Scratch} & \textbf{Padded $0^\circ$} & $\dagger$ & $\dagger$ & \textbf{\m{}0.117 [\m{}0.184, \m{}0.048]} & --\\
\textbf{Scratch} & \textbf{Rotation $-5^\circ$} & \textbf{15.93 [14.43, 17.38]} & \textbf{33.20 [27.05, 39.34]} & \textbf{\m{}0.093 [\m{}0.156, \m{}0.028]} & \textbf{+0.024 [\m{}0.028, +0.077]}\\
\textbf{Scratch} & \textbf{Rotation $+5^\circ$} & \textbf{15.57 [14.25, 16.90]} & \textbf{33.61 [27.05, 39.75]} & \textbf{\m{}0.089 [\m{}0.147, \m{}0.029]} & \textbf{+0.027 [\m{}0.019, +0.074]}\\
SimSiam-FT & CLAHE & $\dagger$ & $\dagger$ & $ -0.004\;[-0.025, +0.017] $ & --\\
SimSiam-FT & Padded $0^\circ$ & $\dagger$ & $\dagger$ & $ -0.032\;[-0.111, +0.051] $ & --\\
SimSiam-FT & Rotation $-5^\circ$ & $ 17.07\;[15.49, 18.55] $ & $ 40.16\;[33.61, 46.31] $ & $ -0.033\;[-0.109, +0.047] $ & $ -0.001\;[-0.020, +0.020] $\\
SimSiam-FT & Rotation $+5^\circ$ & $ 17.52\;[15.92, 18.98] $ & $ 40.57\;[34.43, 46.72] $ & $ -0.048\;[-0.131, +0.033] $ & $ -0.016\;[-0.035, +0.002] $\\
\bottomrule\end{tabular}
\end{table*}

\begin{table*}[!t]
\centering\footnotesize
\caption{Paired SimSiam-FT minus Scratch contrasts within each condition ($N=244$), with 95\% participant-aligned bootstrap intervals. Movement and flip-rate differences are in pp; AUROC differences are on the AUROC scale.}\label{tab:between}
\setlength{\tabcolsep}{4pt}\begin{tabular}{@{}llccc@{}}\toprule
Condition & Movement and flip reference & Movement difference (pp) & Flip-rate difference (pp) & AUROC difference\\\midrule
Original & -- & -- & -- & $ +0.029\;[-0.033, +0.093] $\\
CLAHE & Original & \textbf{\m{}0.95 [\m{}1.55, \m{}0.36]} & $ -1.64\;[-6.97, +3.69] $ & $ +0.041\;[-0.017, +0.099] $\\
\textbf{Padded $0^\circ$} & \textbf{Original} & \textbf{+3.30 [+1.38, +5.12]} & \textbf{+9.02 [+0.81, +17.21]} & \textbf{+0.113 [+0.014, +0.208]}\\
Rotation $-5^\circ$ & Padded $0^\circ$ & \textbf{\m{}6.51 [\m{}7.48, \m{}5.58]} & \textbf{\m{}24.18 [\m{}29.51, \m{}18.85]} & $ +0.089\;[-0.002, +0.177] $\\
Rotation $+5^\circ$ & Padded $0^\circ$ & \textbf{\m{}6.70 [\m{}7.61, \m{}5.83]} & \textbf{\m{}20.90 [\m{}26.23, \m{}15.57]} & $ +0.070\;[-0.028, +0.165] $\\
\bottomrule\end{tabular}
\par\smallskip\footnotesize Bold: 95\% interval excludes zero. Flips use each checkpoint's frozen threshold, so flip-rate differences compare different operating points.
\end{table*}

\subsection{Held-out marker audit}
Against participant-level pathology labels, Scratch discriminated modestly on all three conditions (\cref{tab:marker}). Original-image accuracy (60.3\%) was below the all-negative reference (71.8\%, zero sensitivity), and its Brier score (0.2564) exceeded the cohort-prevalence constant reference (0.2025; descriptive, not a fitted model).

The signed redraw-minus-sham mean was $+0.73\pp$ (95\% bootstrap CI $-0.32$ to $+1.90$; $t$ interval $-0.40$ to $+1.86$). The median participant difference was $-0.05\pp$, and 48.7\% of differences were positive. Redraw-minus-original and sham-minus-original means were also compatible with zero (\cref{fig:marker}). Class-stratified confusion counts imply redraw-versus-original decision flips for 1 to 51 of 78 participants and sham-versus-original flips for 2 to 48; these are bounds, not estimates, because exact paired flips require the participant-level predictions.

In the post hoc absolute analysis, mean movement from the original was 3.312\pp\ for the redraw and 0.686\pp\ for the sham, and the excess absolute movement (\cref{eq:excess}) was 2.626\pp\ (95\% CI 1.816 to 3.582). These unadjusted, descriptive results were obtained after inspecting the held-out data and cannot isolate marker-specific sensitivity.

\subsection{CLAHE and rotation extension}
On the reused validation cohort, original-image AUROC was 0.647 for Scratch and 0.676 for SimSiam-FT (\cref{tab:transforms,fig:transforms}). Padding and resizing alone moved scores by 14.24\pp\ and 17.54\pp\ and flipped 31.6\% and 40.6\% of decisions, respectively; padded-$0^\circ$ AUROC was 0.530 for Scratch and 0.643 for SimSiam-FT. This control does not separate margins, occupancy, scale, and interpolation. From padded $0^\circ$, rotations moved Scratch by 8.78\pp\ and 8.90\pp\ and SimSiam-FT by 2.28\pp\ and 2.20\pp; from the original, total movement was 15.93\pp\ and 15.57\pp\ for Scratch and 17.07\pp\ and 17.52\pp\ for SimSiam-FT.

Within checkpoints (\cref{tab:within}), Scratch AUROC fell against the original by 0.093 at $-5^\circ$ (95\% CI $-0.156$ to $-0.028$) and by 0.089 at $+5^\circ$ ($-0.147$ to $-0.029$), and by 0.117 under padding alone. Against padded $0^\circ$, both Scratch rotation estimates were positive and every rotation interval for both checkpoints included zero; the original-reference loss therefore combines canvas preparation with rotation. SimSiam-FT's original-reference intervals all included zero.

Between checkpoints (\cref{tab:between}), SimSiam-FT moved 6.51\pp\ and 6.70\pp\ less than Scratch under rotation from padded $0^\circ$, but 3.30\pp\ more under padding. Same-condition AUROC intervals included zero for CLAHE and both rotations; the padded-$0^\circ$ contrast was $+0.113$ (95\% CI $+0.014$ to $+0.208$), an exploratory, unadjusted comparison. These contrasts compare discrimination within a condition, not change. The difference in AUROC change from the original (SimSiam-FT change minus Scratch change) was $+0.013$, $+0.085$, $+0.061$, and $+0.041$ for CLAHE, padded $0^\circ$, $-5^\circ$, and $+5^\circ$; these are point estimates, because their paired intervals require joint predictions.

\section{Discussion}
The held-out signed redraw-minus-sham mean was small and compatible with zero, while padded-canvas preparation changed scores substantially for both checkpoints. Interpretation depends on the reference: SimSiam-FT showed little incremental movement under rotation relative to padded $0^\circ$, but its total movement from the original remained about 17\pp. Reporting only the incremental contrast hides the canvas effect; reporting only the total attributes padding effects to rotation.

The marker contrast is specific to the implemented redraw and sham. Redrawing changes typography, orientation, and local texture, whereas the sham matches aggregate $L_1$ change at another location. A null-compatible signed mean does not show that the model ignores markers, and a non-zero mean would not show that marker meaning drives predictions. The post hoc excess absolute movement suggests that matching total pixel change did not make the two edits equivalent for the model, not an isolated effect of marker appearance.

For the extension, Scratch's original-reference AUROC losses under rotation are reference-dependent, because the padded control already lowered AUROC to near chance. Lower score movement is not equivalent to better ranking, calibration, or clinical safety; score compression or distance from the threshold may contribute to SimSiam-FT's low incremental movement but was not tested. Between-checkpoint AUROC intervals spanning zero leave the comparative effect uncertain, and preserved discrimination would require a prespecified noninferiority margin.

\textbf{Practical implications.} Three reporting practices follow from this audit. First, an image edit should be scored against a control edit of matched magnitude in a region of no interest, since the sham alone moved Scratch scores by 0.686\pp\ on average. Second, transformations that need canvas changes should be reported against both the original and a padded control, because the reference changed both the sign and the uncertainty of Scratch's AUROC change. Third, movement, flips at frozen thresholds, and AUROC should be reported together, since a checkpoint can move little yet still discriminate no better.

\textbf{Limitations.} Discrimination was modest (AUROC 0.53 to 0.68). Each evaluated model used one training seed, and the checkpoints differ in seed, budget, and threshold, so no effect can be attributed to SimSiam pretraining. Branch B reused data that informed checkpoint and threshold selection. The 78-person marker cohort reflects selective eligibility, 43 pending decisions, and a single AI-assisted review without independent, pathology-blinded confirmation. Seventeen image paths had conflicting source labels aggregated by the maximum-label rule, and selected-image versus participant-label discordance could not be quantified. Square low-resolution resizing limits generalization to higher-resolution mammography systems \citep{shen2021gmic}. Some intervals were not saved, and participant-level predictions, review records, and images were unavailable for this revision, so exact paired flips, missing intervals, and illustrative examples of the edited inputs could not be produced. Both analyses used digitized film mammograms and participant-level labels, which limits clinical interpretation.

A confirmatory audit should prespecify the absolute endpoint, use independent pathology-blinded review, recruit to the precision target, train matched multi-seed baselines, and evaluate an independent cohort, such as the public RSNA screening dataset \citep{trivedi2026rsna}. Text- or texture-matched shams and same-location controls should separate edit structure from location, and factorial controls should separate padding, scale, aspect ratio, and interpolation.

\section{Conclusion}
In the held-out cohort, the signed redraw-minus-sham interval included zero, while the post hoc absolute contrast showed greater movement for the implemented redraw than for the sham. In the reused validation cohort, Scratch lost about 0.09 AUROC at both rotations relative to original images, but its changes from padded $0^\circ$ were uncertain, as were same-condition between-checkpoint AUROC contrasts for CLAHE and both rotations. Edit controls and image references change how score instability should be read.

\section*{Declarations}
\textbf{Data availability.} CBIS-DDSM is available through TCIA (CC BY 3.0); images are not redistributed. All values analysed here are reported in this paper. Exact reruns require private frozen manifests, review records, participant-level predictions, checkpoints, and the local JPEG export.

\textbf{Code availability.} \url{https://github.com/Mehedi16009/Breast_cancer_mammo_marker_audit} contains mapping, evaluation, and transformation code. SimSiam training code and run records remain private, preventing exact public reproduction of that arm.

\textbf{AI assistance.} An AI writing assistant helped organize and edit the text; the authors verified all content and take full responsibility for it.

\bibliographystyle{unsrtnat}
\bibliography{references}
\end{document}